\documentclass[10pt,twocolumn,letterpaper]{article}

\usepackage{cvpr}              
\usepackage{booktabs}
\usepackage{colortbl}
\usepackage{comment}
\definecolor{oursrow}{rgb}{0.88,0.96,0.99}
\usepackage{microtype}
\usepackage{multirow}
\usepackage{array}
\usepackage{tabularx}
\usepackage{tikz}
\usetikzlibrary{arrows.meta,positioning,calc,fit}
\graphicspath{{img/}}

\usepackage{booktabs}
\usepackage{xcolor}
\usepackage{colortbl}

\definecolor{oursblue}{RGB}{232,245,253}
\definecolor{cvprblue}{rgb}{0.21,0.49,0.74}
\usepackage[pagebackref,breaklinks,colorlinks,allcolors=cvprblue]{hyperref}

\newcommand{\titleicon}{%
  \raisebox{-0.28\height}[0.72\height][0pt]{%
    \includegraphics[height=0.85cm]{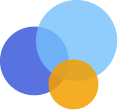}%
  }%
}

\title{%
  \texorpdfstring{\titleicon\hspace{0.2em}}{}%
  GaussianDiT: 3D Gaussian Scene Generation with Spatial Latent Diffusion%
  \texorpdfstring{\vspace{-4pt}}{}%
}

\author{
Runyi Yang\textsuperscript{1},
Mengjiao Ma\textsuperscript{1},
Letian Shi\textsuperscript{1},
Deheng Zhang\textsuperscript{1},
Kanzhi Wu\textsuperscript{2}, \\
Lei Sun\textsuperscript{1},
Luc Van Gool\textsuperscript{1},
Ajad Chhatkuli\textsuperscript{1,\textdagger},
Danda Pani Paudel\textsuperscript{1,\textdagger} \\[0.3em]
{\normalsize
\textsuperscript{1}INSAIT, Sofia University ``St. Kliment Ohridski''
\quad
\textsuperscript{2}vivo Mobile Communication Co., Ltd.
} 
{\small \textsuperscript{\textdagger}Equal supervision}
}

\begin{document}

\twocolumn[{%
  \renewcommand\twocolumn[1][]{#1}%
  \maketitle
  \begin{center}
  \vspace{-20pt}
  \includegraphics[width=\linewidth, trim=0 0 0pt 0, clip]{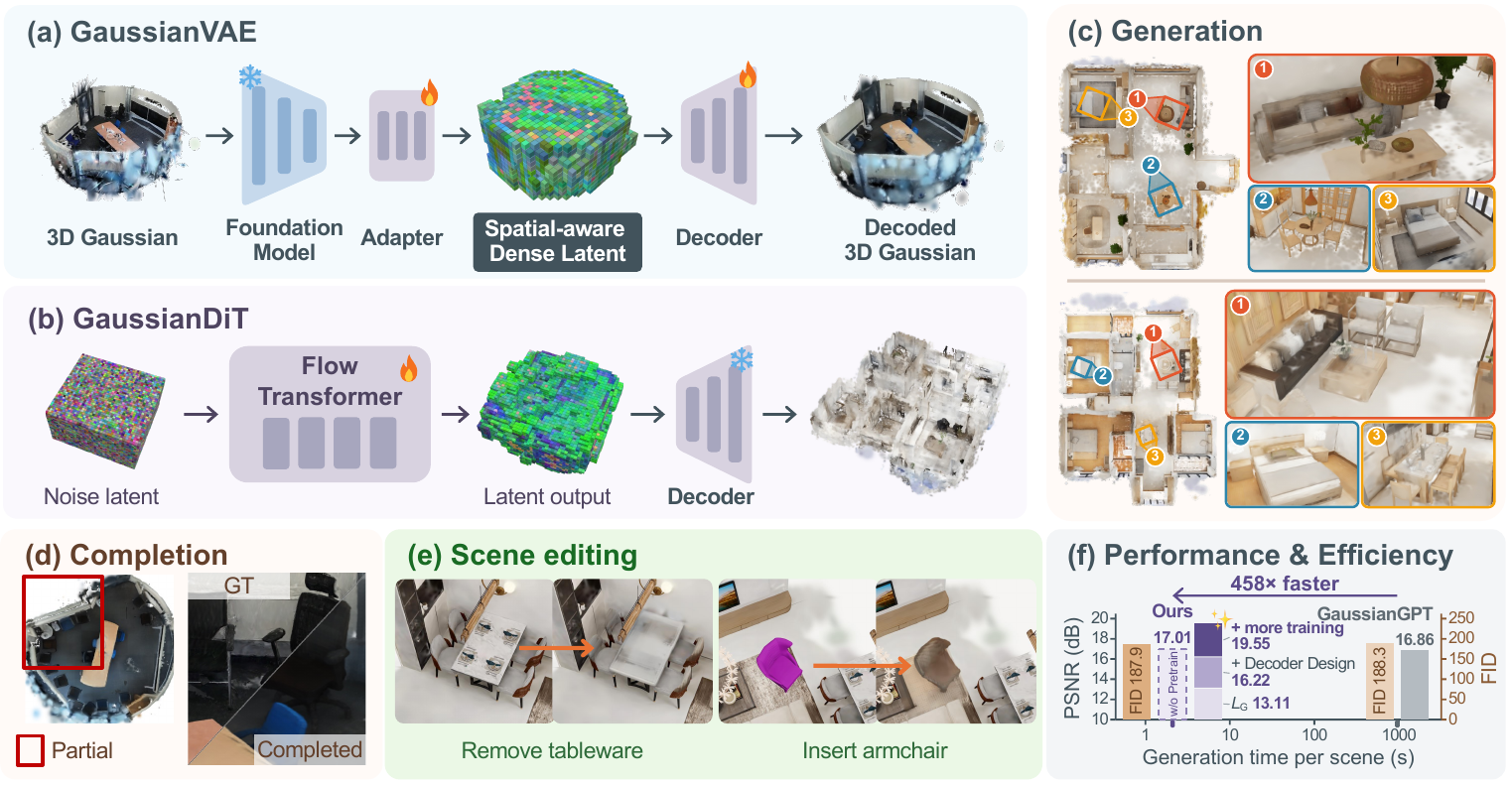}
  
  \end{center}
  \vspace{-10pt}
  \phantomsection
    \captionof{figure}{
        \textbf{Overview of GaussianDiT.}
        (a) We encode 3D Gaussian scenes into a dense spatial latent representation and reconstruct them with a Gaussian decoder.
        (b) Spatial-aware dense latents are denoised by a flow transformer, then decoded into 3D Gaussian scenes.
        The learned scene prior supports (c) unconditional scene
        generation and (d) scene completion from partial observations and (e) Scene editing. (f) we compare the performance and efficiency with GaussianGPT and main variants of our compoments.
    }
  \vspace{1.5em}
\label{fig:teaser}
}]
\begin{abstract}
Structured latent diffusion can now generate high fidelity single 3D object Gaussians, while practical scene-level counterparts remain limited in scope and fidelity.
We present GaussianDiT, a framework for fast generation of indoor 3D Gaussian scenes via diffusion. We first learn a compact and structured full scene Gaussian encoder by leveraging a pretrained 3DGS foundation model in our generative architecture.
We thus construct the GaussianVAE with a hierarchical adaptive decoder that can produce varying number of Gaussian primitives in hierarchically decoded cells. Consequently, the number of latents remains limited, and generation becomes tractable with a single flow transformer. Despite this simple design, we enable several generative applications with improved performance and a large speedup.
On a corpus of more than 7{,}000 indoor scenes, GaussianDiT improves geometric coverage from 40.6\% to 64.1\% over the autoregressive baseline and yields better completions. Compared to the state-of-the-art GaussianGPT, sampling a scene takes roughly two seconds, which is 458$\times$ faster. The homepage is at \href{https://insait-institute.github.io/GaussianDiT/}{https://insait-institute.github.io/GaussianDiT/}.
\end{abstract}

\vspace{-1em}
\section{Introduction}
Generating realistic 3D scenes requires representations that capture both spatial structure and visual appearance. 
At the object level, learned 3D latent representations have enabled the generation of high fidelity assets~\cite{xiang2025structured,xiang2025trellis2,zhao2026hunyuan3d20,yan2026generative3dgaussianslearned,zhou2024diffgs}.
In particular, unified structured latents~\cite{xiang2025structured, xiang2025trellis2, yan2026generative3dgaussianslearned} organize latents on a spatial grid, enabling decoding of the object's 3D Gaussian Splats (3DGS) \cite{kerbl3Dgaussians}. Yet scene-level latent diffusion still lags behind its object counterpart in fidelity, adaptivity, and the range of tasks it supports.

We are interested in building a \emph{native}, high fidelity 3D scene generation framework for 3DGS, using diffusion modeling. Unlike object-based scene generation approaches~\cite{lin2025partcrafter,chen2025trellisworld} conditioned on images, native scene latents provide a unified solution for unconditional generation, reconstruction, completion or restoration~\cite{von2026gaussiangpt}. However, existing approaches struggle in native latent design, diffusion-based generation or adaptive gaussian density, all of which are non-trivial in the context of whole scenes.
Can3TOK~\cite{gao2025can3tok} learns canonical scene tokens and
demonstrates generation but with a fixed Gaussian number. L3DG~\cite{roessle2024l3dg} places quantized latents on sparse voxel grid similar to recent object latents~\cite{xiang2025structured,xiang2025trellis2} but decodes a single gaussian per voxel limiting fidelity. GSVoxel~\cite{qian2026gsvoxelfittingfreestructuredlatents} uses a continuous structured latent but again with fixed gaussians per voxel and further requires the multistage flow model of ~\cite{xiang2025trellis2} for generation, conditioned on aerial images. Spar3S~\cite{lucas2026spar3s} proposes a similar conditional generation with fixed Gaussians per voxel.
GaussianGPT~\cite{von2026gaussiangpt} proposes autoregressive generation of structured Gaussian scene latents for modeling indoor scenes, thereby enabling unconditional generation, completion and outpainting at improved fidelity. Yet, the autoregressive modeling costs both speed and introduces error accumulation~\cite{meng2025pointnspautoregressive3dpoint}. Furthermore, scene 3DGS latents useful for autoregressive generation or for that matter, scene understanding, are not necessarily suitable for diffusion-based generation. 

Two important gaps exist in 3DGS scene generation. First, previous methods train the scene latent from scratch, which is sub-optimal given the well-developed foundation models~\cite{li2025scenesplat,wu2025sonata,li2026chorus} for scene understanding. Recent developments in generative modeling of images show improved training on top of existing~\cite{zheng2025rae} or modified~\cite{chen2025aligntok} foundation models for image understanding. However, leveraging similar priors in scene generation, although highly attractive, is equally non-trivial. Second, the generative transformer and the VAE's decoder add conflicting requirements on the scene latent, as scene generation must reconcile spatial coverage and visual fidelity under the limited data and model capacity. The diffusion model stays tractable only if the latent is compact, so that the number of latents to be generated remain within bounds. Therefore, the decoder must be designed together with the encoder, to extract the Gaussians adaptively from the compact generated latents. 


We address these gaps with GaussianDiT, a novel framework for generating 3DGS scene adaptively with a single diffusion transformer. To that end, we first develop a scene latent Encoder that uses a pretrained 3DGS foundation model~\cite{li2026chorus} with an Attention Adapter~\cite{chen2025aligntok}.
The encoder combines multiscale features from the foundation model with the original Gaussian attributes, bringing contextual information together with the local geometry and appearance required for faithful reconstruction. In the absence of such adaptation, the required appearance information can simply get suppressed by the foundation model.
The Attention Adapter then aggregates these features into compact spatial latents.
The Hierarchical Adaptive Gaussian Decoder then progressively predicts occupancy, and crucially the adaptive Gaussian counts with Gaussian attributes, thus recovering fine appearance details. Together, these form our GaussianVAE trained with the VAE loss. Our VAE design allows us to use a single Spatial Rectified Flow Transformer to jointly generate latent feature  and cell presence indicators in a single diffusion process, unlike the multistage diffusion pipelines~\cite{xiang2025trellis2,qian2026gsvoxelfittingfreestructuredlatents}.
We train the transformer with clean latent prediction and a velocity loss~\cite{li2025back,xu2026pointdit}.
The same model supports unconditional generation and completion from partial spatial context.
Figure~\ref{fig:method} presents the Gaussian Scene Encoder in (a), (b) the Hierarchical Gaussian Decoder, (c) their attention layers , and (d) Spatial Rectified Flow.

We train and evaluate GaussianDiT on a corpus of over 7{,}000 indoor scenes~\cite{li2025scenesplat}, covering Gaussian reconstruction, scene generation, and completion from partial spatial context. Our evaluation includes controlled experiments on the spatial latent training, and adaptive decoding. Fig.~\ref{fig:teaser} (f) concisely summarizes the advantage of our diffusion framework compared to a recent state-of-the-art approach GaussianGPT, with a 458$\times$ speedup from the single latent flow transformer and improved fidelity from the GaussianVAE design.

Our contributions can be summarized as follows:
\begin{itemize}
    \item We introduce GaussianDiT, a framework for Gaussian scene generation through Spatial Latent Flow. A single Rectified Flow Transformer jointly generates continuous spatial latents and their spatial support, enabling unconditional generation and scene completion with large improvements in efficiency.

    \item We develop a GaussianVAE trained with an adapter on top of a 3DGS foundation model, which combines multiscale scene features for compact scene latent. We design a hierarchical adaptive decoder in order to produce appearance primitives with adaptive resolution and sparsity simplifying the generation, with improved fidelity.

    \item We evaluate scene reconstruction, generation, and completion, as well as showcase semantic editing for 3D scene Gaussian Splats. We show state-of-the-art results on the 3D Gaussian Splatting generation with high efficiency on whole scenes, and provide controlled analyses on designs.
\end{itemize}

\section{Related Work}
\label{sec:related}

\subsection{3D Generation}
DreamFusion~\cite{poole2022dreamfusion}, Magic3D~\cite{lin2023magic3d}, and their successors~\cite{wang2023prolificdreamer,tang2024dreamgaussian,shi2024mvdream} optimize 3D assets using pretrained image diffusion priors, while reconstruction models~\cite{liu2023zero123,hong2024lrm} lift generated views to 3D.
Other approaches learn generative representations directly from 3D data, such as point clouds~\cite{Zhou_2021_ICCV,zeng2022lion,nichol2022pointe}, meshes~\cite{gao2022get3d,siddiqui2024meshgpt}, and implicit fields~\cite{jun2023shape-e,zhang3dshape2vecset,zhang2024clay}.
OctFusion~\cite{xiong2024octfusion}, OctGPT~\cite{wei2025octgpt}, and XCube~\cite{ren2023xcube} use octree or sparse voxel hierarchies for diffusion and autoregressive generation.
For Gaussian representations, GaussianCube~\cite{zhang2024gaussiancube} arranges a fixed number of primitives on a regular grid through optimal transport, and DiffGS~\cite{zhou2024diffgs} models Gaussian probabilities and attributes through continuous functions.
TRELLIS~\cite{xiang2025structured,xiang2025trellis2} constructs sparse spatial latents from multiview image features and supports decoding into multiple 3D representations.
Our work focuses on spatial representations that reconciles both scene coverage and local Gaussian detail.

\subsection{Native 3D Scene Generation}
Native scene generators learn distributions directly over 3D scene representations, such as object layouts~\cite{paschalidou2021atiss,tang2024diffuscene}, semantic occupancy~\cite{lee2024semcity,liu2024pdd}, or distance fields~\cite{wu2024blockfusion,meng2024lt3sd}.
For Gaussian scenes, L3DG~\cite{roessle2024l3dg} learns a sparse VQ-VAE~\cite{van2017vqvae} over grid-assigned primitives for latent diffusion, while Can3Tok~\cite{gao2025can3tok} compresses Gaussian sets through learned canonical queries in a transformer VAE.
GS-Voxel~\cite{qian2026gsvoxelfittingfreestructuredlatents} and SPAR3S~\cite{lucas2026spar3s} encode voxel geometry and local Gaussian attributes into sparse latents for image-conditioned scene generation.
TriFold~\cite{wang2026trifoldfoldingirregular3d} combines triplane latents with adaptive Gaussian set decoding and conditional flow matching.
GaussianGPT~\cite{von2026gaussiangpt} serializes discrete position and feature tokens for autoregressive generation, completion, and outpainting.
Fixed token orders also limit autoregressive image generators~\cite{tian2024var,li2024mar} and are ill-suited to unordered 3D data~\cite{zhang2025g3pt,meng2025pointnspautoregressive3dpoint}.
Image and video driven methods~\cite{yu2024wonderjourney,yu2025wonderworld,shen2026lyra2} instead lift views into 3D, often through feed-forward Gaussian prediction~\cite{charatan2024pixelsplat,chen2024mvsplat}, without a native scene prior.
GaussianDiT generates continuous latent features with a single rectified flow transformer.

\subsection{Rectified Flow and Foundation Models}
Diffusion models~\cite{sohl2015deep,ho2020denoising,song2021scoresde,karras2022edm,rombach2022high} and flow matching~\cite{lipman2023flow,liu2023rectifiedflow,albergo2023stochastic} on Diffusion Transformers~\cite{Peebles2022DiT,ma2024sit,esser2024sd3} are now standard in generative modeling.
JiT~\cite{li2025back} combines clean data prediction~\cite{salimans2022progressive} with velocity supervision, which suits high-dimensional tokens such as our scene latents, and PointDiT~\cite{xu2026pointdit} adopts it for 3D point maps.
Diffusion Forcing~\cite{chen2024diffusionforcing} assigns per-token noise levels, whereas inpainting and editing often condition a pretrained model at inference only~\cite{lugmayr2022repaint,meng2022sdedit}.
Connecting understanding and generation, REPA~\cite{yu2024representation} and its variants~\cite{yao2025vavae,leng2025repae} align generative features with pretrained encoders~\cite{oquab2024dinov2,he2022mae,radford2021clip}.
RAE~\cite{zheng2025rae,tong2026raet2i}, VFM-VAE~\cite{bi2026vfmvae}, and AlignTok~\cite{chen2025aligntok} directly incorporate pretrained visual encoders into latent spaces for image generation.
For Gaussian scenes, understanding has moved from per-scene language fields~\cite{qin2024langsplat,zhou2024feature3dgs} to pretrained encoders~\cite{li2025scenesplat,li2026chorus,gsembedding2026}.
We adapt multiscale features from such a model~\cite{li2026chorus} into spatial Gaussian latents with the same motivation, using an attention adapter that reinjects individual Gaussian attributes.

\section{Method}
\label{sec:method}

\begin{figure*}[htbp]
    \centering
    \includegraphics[width=\linewidth]{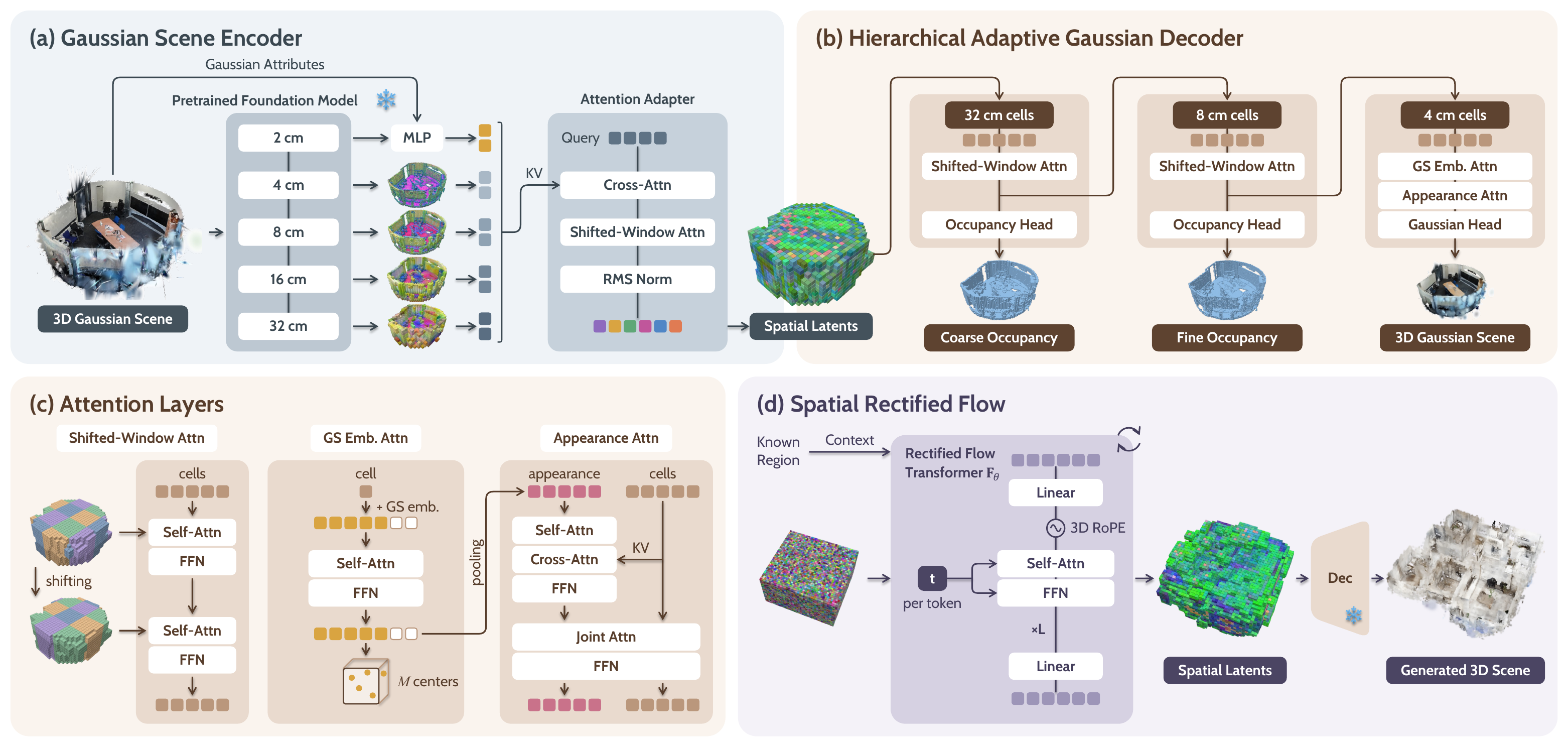}
    \caption{
        \textbf{Overview of GaussianDiT.}
        (a) The encoder combines pretrained multiscale features with local Gaussian attributes into spatial latents.
        (b) The hierarchical adaptive decoder progressively predicts occupancy, primitive counts, and Gaussian attributes.
        (c) Attention operates across cells, within Gaussian sets, and between geometry and appearance.
        (d) A rectified flow Transformer jointly generates latent features and spatial support, optionally conditioned on known regions.
        The frozen decoder converts these latents into 3D Gaussian scenes.
    }
    \label{fig:method}
    \vspace{-10pt}
\end{figure*}

GaussianDiT generates directly renderable indoor scenes within a specified metric volume $\mathcal{B}$, optionally conditioned on known spatial regions.
We represent a scene as a set of 3D Gaussians~\cite{kerbl3Dgaussians,li2025scenesplat},
$\mathcal{G}=\{g_i\}_{i=1}^{N}$, where
$g_i=(\mathbf{p}_i,\mathbf{s}_i,\mathbf{q}_i,\alpha_i,\mathbf{c}_i)$
contains a center, positive scales, a unit rotation quaternion, opacity, and RGB color.
The covariance is
$\boldsymbol{\Sigma}_i=\mathbf{R}(\mathbf{q}_i)
\operatorname{diag}(\mathbf{s}_i^2)\mathbf{R}(\mathbf{q}_i)^\top$.

As shown in Fig.~\ref{fig:method}, we first train GaussianVAE, comprising an encoder built on a pretrained foundation model (Sec.~\ref{sec:gs_encoder}) and a Hierarchical Adaptive Gaussian Decoder (Sec.~\ref{sec:gs_decoder}).
We then freeze GaussianVAE and train a DiT with rectified flow for unconditional generation and scene completion (Sec.~\ref{sec:latent_diffusion}).

\subsection{3D Gaussian Scene Encoder}
\label{sec:gs_encoder}

Pretrained visual representations can support generative representation learning with better convergence and fidelity~\cite{yu2024representation,chen2025aligntok}.
Under the same motivations, we initialize a hierarchical point encoder~\cite{wu2024ptv3}  from Chorus~\cite{li2026chorus} as the foundation model to extract multiscale scene features.
An attention adapter fuses these features with local Gaussian embeddings to predict one posterior mean per coarse grid cell.

\paragraph{Multiscale and local features.}
The foundation model extracts scene features at multiple resolutions by processing one representative Gaussian per occupied fine cell.
To retain local detail, a shared MLP combines each Gaussian's attributes and relative position with its corresponding the corresponding feature from fine level of the foundation model.
We then pool these embeddings within fine cells to obtain local features that complement the coarser scene features.

\paragraph{Attention adapter.}
We organize the latent representation on coarse grid cells $\mathcal{S}$, including cells containing Gaussians and selected nearby empty cells.
Within each cell, learned queries aggregate the local Gaussian features and multiscale backbone features through cross-attention.
Relative position and resolution embeddings indicate the location and scale of each input feature.
Cells without input features receive a learned embedding.
Shifted-window attention~\cite{liu2021swin} then exchanges information across cells.
A final projection followed by RMS normalization produces one $C$-dimensional posterior mean $\mathbf{m}_v$ per cell $v\in\mathcal{S}$.

\subsection{Hierarchical Adaptive Gaussian Decoder}
\label{sec:gs_decoder}

\begin{figure}[t]
    \centering
    \includegraphics[width=\linewidth]{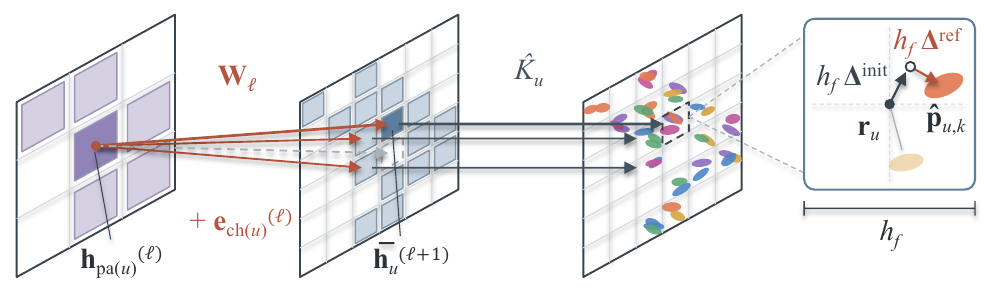}
    \caption{
        \textbf{Hierarchical Adaptive Gaussian decoding.}
        A 2D schematic of cell refinement and adaptive Gaussian allocation.
        The inset shows center prediction through initial and residual offsets.
    }
    \label{fig:decoder}
    \vspace{-1em}
\end{figure}

The Hierarchical Adaptive Gaussian Decoder reconstructs fine scene structure from coarse spatial latents through hierarchical cell refinement and adaptive Gaussian allocation.
Figure~\ref{fig:method}(b) shows its architecture, while Fig.~\ref{fig:decoder} illustrates cell refinement and Gaussian placement.

\paragraph{Spatial structure and primitive counts.}
At coarse and intermediate decoder levels, Shifted-Window Attention updates cell features before an Occupancy Head selects occupied subcells.
Each coarse cell is the parent of its finer subdivisions, or children.
A selected child $u$ inherits its parent's context together with a learned embedding of its position within that parent:
\begin{equation}
    \overline{\mathbf{h}}^{(\ell+1)}_u
    = \mathbf{W}_\ell
      \mathbf{h}^{(\ell)}_{\operatorname{pa}(u)}
    + \mathbf{e}^{(\ell)}_{\operatorname{ch}(u)},
    \label{eq:child_feature_initialization}
\end{equation}
where $\mathbf{h}^{(\ell)}$ denotes cell features at level $\ell$,
$\operatorname{pa}(u)$ identifies the parent, and
$\operatorname{ch}(u)$ indexes the child's relative position.
The learned projection $\mathbf{W}_\ell$ transfers parent features, while
$\mathbf{e}^{(\ell)}_{\operatorname{ch}(u)}$ distinguishes child positions.
Context from neighboring cells refines these initial features before further decoding.
At the finest resolution, the decoder predicts a primitive count $\widehat{K}_u$ for each occupied cell $u\in\widehat{\mathcal{O}}_f$, up to a per-cell maximum $K_{\max}$.

\paragraph{Geometry and appearance.}
For each occupied cell, GS Embedding Attention produces initial center offsets
$\boldsymbol{\Delta}^{\mathrm{init}}_{u,k}$ and geometry features for its $\widehat{K}_u$ primitives.
Pooling these features initializes an appearance stream.
Appearance Attention uses neighboring spatial context to jointly refine geometry and appearance (Fig.~\ref{fig:method}(c)).
The Gaussian Head then predicts color, opacity, scale, rotation, and residual center offsets
$\boldsymbol{\Delta}^{\mathrm{ref}}_{u,k}$.
As in the Fig.~\ref{fig:decoder}, the final center is
\begin{equation}
    \widehat{\mathbf{p}}_{u,k}
    = \mathbf{r}_u + h_f\left(
        \boldsymbol{\Delta}^{\mathrm{init}}_{u,k}
        + \boldsymbol{\Delta}^{\mathrm{ref}}_{u,k}
    \right),
    \label{eq:decoded_gaussian_position}
\end{equation}
where $\mathbf{r}_u$ is the cell center, $h_f$ is its edge length,
and both offsets are expressed in cell units.
Combining the local Gaussian sets yields the reconstructed scene
$\widehat{\mathcal{G}}$.

\subsection{GaussianVAE Training}
\label{sec:ae_training}
\paragraph{Spatial Gaussian posterior.}
For each coarse cell $v \in \mathcal{S}$, let
$\mathbf{z}_v \in \mathbb{R}^{C}$ denote its latent vector.
We model this vector with a Gaussian posterior whose mean
$\mathbf{m}_v$ is predicted by the encoder
(Sec.~\ref{sec:gs_encoder}).
Its scalar standard deviation $\tau_v$ is sampled uniformly
from $(0, \tau_{\max})$ during training.
Collecting the latent vectors and standard deviations as
$\mathbf{Z} = (\mathbf{z}_v)_{v \in \mathcal{S}}$ and
$\boldsymbol{\tau} = (\tau_v)_{v \in \mathcal{S}}$,
respectively, we define the factorized scene posterior as
\begin{equation}
    q_{\phi}(\mathbf{Z} \mid \mathcal{G}, \boldsymbol{\tau})
    =
    \prod_{v \in \mathcal{S}}
    \mathcal{N}\!\left(
        \mathbf{z}_v;
        \mathbf{m}_v,
        \tau_v^2 \mathbf{I}_{C}
    \right).
\end{equation}
We draw reparameterized posterior samples~\cite{VAE} and gradually increase $\tau_{\max}$ during training.
We additionally set a random subset of cell latent vectors to zero while retaining their coordinates.
The Hierarchical Gaussian Decoder reconstructs the original scene from the resulting latents.

\paragraph{Training objective.}
The training objective combines spatial, Gaussian, and rendering supervision:
\begin{equation}
        \mathcal{L}_{\mathrm{VAE}}
        = \mathbb{E}\Big[
            \sum_\ell\lambda_{\mathrm{occ}}^{(\ell)}
            \mathcal{L}_{\mathrm{occ}}^{(\ell)}
            +\lambda_K\mathcal{L}_K
            +\lambda_G\mathcal{L}_G
            +\lambda_R\mathcal{L}_R
        \Big].
    \label{eq:autoencoder_objective}
\end{equation}
Here, $\mathcal{L}_{\mathrm{KL}}
= D_{\mathrm{KL}}\bigl(
q_\phi(\mathbf{Z}\mid\mathcal{G},\boldsymbol{\tau})
\,\|\,p(\mathbf{Z})\bigr)$,
with the standard Gaussian prior
$p(\mathbf{Z})=\prod_{v\in\mathcal{S}}
\mathcal{N}(\mathbf{z}_v;\mathbf{0},\mathbf{I}_C)$.
The expectation covers training scenes, sampled regions and views, posterior sampling, and latent masking~\cite{he2022mae}.
The occupancy losses supervise spatial refinement at each decoder level using weighted binary cross-entropy.
$\mathcal{L}_K$ provides supervision for the number of primitives in each occupied cell.

The Gaussian loss $\mathcal{L}_G$ matches predicted and target primitives within each cell using a Sinkhorn assignment~\cite{cuturi2013sinkhorn}, penalizing differences in position, covariance, color, and opacity.
The assignment is held fixed during backpropagation.
Transparent null targets penalize the opacity of unmatched predictions.
The rendering loss $\mathcal{L}_R$ compares reconstructed and source Gaussian regions from the same cameras.
It combines RGB and opacity $L_1$ losses, $1-\operatorname{SSIM}$, and depth error normalized by camera distance. During the GaussianVAE training, the pretrained Gaussian foundation model is frozen.

\subsection{Spatial Rectified Flow}
\label{sec:latent_diffusion}

We freeze GaussianVAE and train a Rectified Flow Transformer to jointly generate latent features and spatial support, as shown in Fig.~\ref{fig:method}(d).

\paragraph{Scene tokens.}
We standardize posterior means using the training-set mean $\mathbf{m}_{\mathrm{data}}$ and a scalar scale $\sigma_{\mathrm{data}}$:
$\mathbf{y}_v=(\mathbf{m}_v-\mathbf{m}_{\mathrm{data}})/\sigma_{\mathrm{data}}$ for $v\in\mathcal{S}$, and $\mathbf{y}_v=\mathbf{0}$ otherwise.
The support indicator $\beta_v$ is $+1$ inside $\mathcal{S}$ and $-1$ outside.
Latent support includes selected empty cells, while the Hierarchical Gaussian Decoder predicts finer geometric occupancy.
Let $\mathcal{B}$ partition the scene lattice into blocks of $P$ neighboring cells.
Each block receives a token that concatenates cell features and support indicators in a fixed spatial order:
\begin{equation}
    \begin{aligned}
        \mathbf{x}_{0,j}
        &= [\mathbf{y}_{v_1},\ldots,\mathbf{y}_{v_P},
            \beta_{v_1},\ldots,\beta_{v_P}],\\
        D &= P(C+1),\qquad \mathbf{x}_{0,j}\in\mathbb{R}^{D}.
    \end{aligned}
    \label{eq:diffusion_token}
\end{equation}
Grouping reduces sequence length while preserving individual cell features.
The Rectified Flow Transformer $G_\theta$ follows DiT~\cite{Peebles2022DiT} and uses 3D rotary positions~\cite{su2024roformer}, floor-relative height embeddings, and per-token time conditioning.

\paragraph{Clean prediction with flow matching.}
We interpolate between clean tokens and Gaussian noise~\cite{lipman2023flow,liu2023rectifiedflow}:
\begin{equation}
    \mathbf{x}_{t_j,j}
    =(1-t_j)\mathbf{x}_{0,j}+t_j\boldsymbol{\epsilon}_j,
    \qquad
    \boldsymbol{\epsilon}_j\sim\mathcal{N}(\mathbf{0},\mathbf{I}_D),
    \label{eq:latent_noise_path}
\end{equation}
where $t=0$ denotes data and $t=1$ denotes noise.
Unknown tokens within a scene share the sampled time.
Following JiT~\cite{li2025back}, $G_\theta$ predicts clean tokens $\widehat{\mathbf{x}}_{0,j}$ and is trained with velocity supervision.
Let $\mathcal{U}$ index unknown tokens in a minibatch.
We minimize
\begin{equation}
    \mathcal{L}_{\mathrm{flow}}
    =\mathbb{E}\!\left[
        \frac{1}{D\max(1,|\mathcal{U}|)}
        \sum_{j\in\mathcal{U}}
        \frac{
            \|\widehat{\mathbf{x}}_{0,j}
            -\mathbf{x}_{0,j}\|_{\boldsymbol{\Lambda}}^2
        }{\max(t_j,t_{\min})^2}
    \right],
    \label{eq:latent_diffusion_loss}
\end{equation}
where $\|\mathbf{e}\|_{\boldsymbol{\Lambda}}^2
=\mathbf{e}^{\top}\boldsymbol{\Lambda}\mathbf{e}$ and
$\boldsymbol{\Lambda}
=\operatorname{diag}(\mathbf{I}_{PC},\lambda_\beta\mathbf{I}_P)$
balances feature and support errors.
The $1/t_j^2$ weighting yields velocity regression, with $t_{\min}$ capping the weight near the clean endpoint.

\paragraph{Conditioning and sampling.}
Known blocks form the spatial context $\mathcal{C}$.
We train with empty context, observations on one side of a vertical plane, or observations surrounding an interior hole.
Known tokens receive independently sampled low noise levels, participate in the same attention sequence, and are excluded from $\mathcal{L}_{\mathrm{flow}}$.
Contexts support unconditional generation, completion, and outpainting within $\mathcal{B}$.

At inference, unknown tokens start from Gaussian noise.
We integrate the predicted velocity from noise to data using:
\begin{equation}
    \frac{\mathrm{d}\mathbf{x}_{t,j}}{\mathrm{d}t}
    =\frac{\mathbf{x}_{t,j}-\widehat{\mathbf{x}}_{0,j}}{t},
    \qquad t:1\rightarrow0.
    \label{eq:flow_sampling}
\end{equation}
Before each step, known tokens are refreshed with lightly noised observations, and their clean values are restored after integration.
We retain cells with positive support indicators and reconstruct with the frozen decoder. 
\section{Experiments}
\label{sec:experiments}
\begin{figure*}
    \centering
    \includegraphics[width=0.95\linewidth]{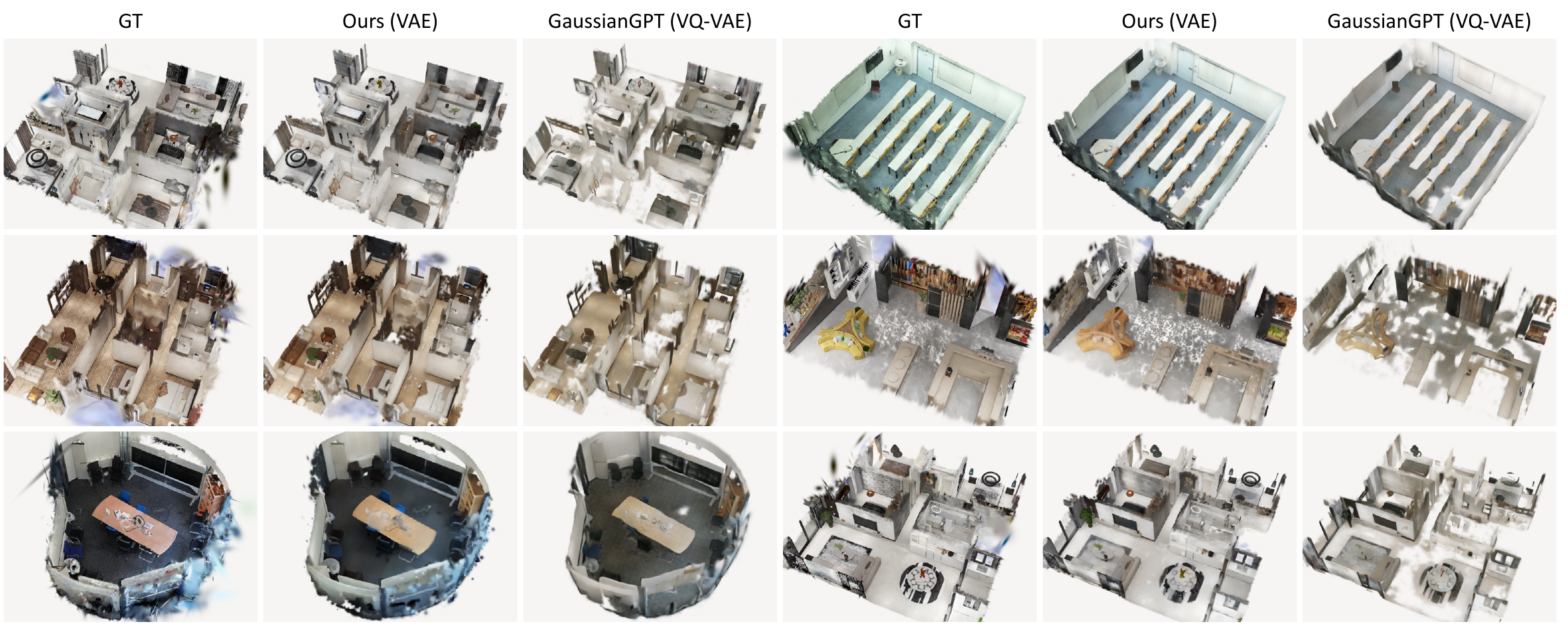}
    \caption{\textbf{Qualitative comparison of Gaussian scene tokenization.}
    Each triplet shows the source Gaussian scene (GT) and reconstructions
    from GaussianVAE and GaussianGPT at the same viewpoint.}
    \label{fig:vae_reconstruction}
\end{figure*}
\subsection{Experimental Setup}
\label{sec:experimental_setup}

\paragraph{Data.}
Our corpus contains 7,314 indoor Gaussian sources from the SceneSplat collections~\cite{li2025scenesplat,ma2026scenesplat++} and InteriorGS (Tab.~\ref{tab:data}).
Source groups are partitioned before spatial tiling.
The initial training and validation partitions support training and development and test partition is reserved for the main comparisons. Scenes retain metric scale and RGB attributes. More implementation details, hyperparameter settings and experimental settings are in supplements.

\begin{table}[t]
\centering
\caption{\textbf{Indoor Gaussian corpus.} Initial source splits before tiling and mean source-reconstruction quality.}
\label{tab:data}
\footnotesize
\setlength{\tabcolsep}{6.7pt}
\resizebox{0.98\linewidth}{!}{%
\begin{tabular}{lrrrcc}
\toprule
Family & Train & Val. & Test & PSNR & SSIM \\
\midrule
ScanNet~\cite{dai2017scannet}              & 1,201 & 100 & 312 & 28.96 & 0.867 \\
ScanNet++~\cite{yeshwanth2023scannetpp}            &   856 &  50 &  50 & 28.97 & 0.931 \\
Matterport3D regions~\cite{chang2017matterport3d} & 1,396 & 216 & 370 & 32.35 & 0.916 \\
ARKitScenes~\cite{baruch2021arkitscenes}          & 1,192 &  44 &  54 & 31.63 & 0.907 \\
Hypersim~\cite{roberts2021hypersim}             &   363 &  46 &  46 & 32.51 & 0.942 \\
Replica~\cite{straub2019replica}              &    16 &   1 &   1 & 39.43 & 0.978 \\
InteriorGS houses    &   808 &  91 & 101 & --    & -- \\
\midrule
Total                & 5,832 & 548 & 934 & 30.86 & 0.906 \\
\bottomrule
\end{tabular}%
}
\end{table}

\subsection{Gaussian Scene Tokenization}
\label{sec:reconstruction_results}

\begin{table}[t]
\centering
\caption{\textbf{Gaussian scene reconstruction.} Source-Gaussian renders provide appearance references. GaussianVAE and GaussianGPT use all 934 test sources. CD is scaled by $10^3$.}
\label{tab:gaussian_representation}
\footnotesize
\setlength{\tabcolsep}{9.1pt}
\resizebox{0.98\linewidth}{!}{%
\begin{tabular}{lcccc}
\toprule
Method & PSNR$\uparrow$ & SSIM$\uparrow$ & LPIPS$\downarrow$ & CD$\downarrow$ \\
\midrule
Can3Tok & 9.74 & 0.315 & 0.868 & 2752 \\
DiffGS & 9.54 & 0.227 & 0.772 & 457.88 \\
GaussianGPT & 16.86 & 0.562 & 0.481 & 13.85 \\
\rowcolor{oursrow}
\textbf{GaussianVAE} & \textbf{19.55} & \textbf{0.635} & \textbf{0.452} & \textbf{0.39} \\
\bottomrule
\end{tabular}%
}
\end{table}

We evaluate scene tokenization through reconstruction of the input Gaussian scenes, measuring the geometry and appearance retained by the spatial latents.
GaussianVAE achieves the best reported PSNR, SSIM, LPIPS, and CD among the compared representations in Tab.~\ref{tab:gaussian_representation}.
Relative to GaussianGPT, PSNR improves by 2.69\,dB, accompanied by a substantial reduction in CD.
The consistent improvements across rendered views and Gaussian centers show that the representation preserves visual appearance together with the spatial distribution of primitives.

Figure~\ref{fig:vae_reconstruction} illustrates these improvements across residential interiors, a classroom, and a meeting room.
GaussianVAE preserves room subdivisions and furniture arrangements, while recovering local structures such as repeated classroom desks.
The contrasting surfaces in the meeting room further demonstrate the preservation of appearance alongside scene geometry.
These reconstructions are essential for scene generation, where the latent representation must retain both the arrangement of scene elements and the information required to render them faithfully, establishing the fidelity of the representation used by the flow transformer.

\subsection{Scene Generation, Completion, and Editing}
\label{sec:generation_results}

\begin{table}[t]
\centering
\caption{\textbf{Unconditional generation.} KID and MMD-CD are scaled by $10^3$, and COV-CD is a percentage.}
\label{tab:unconditional_generation}
\footnotesize
\setlength{\tabcolsep}{7.2pt}
\resizebox{0.98\linewidth}{!}{%
\begin{tabular}{lcccc}
\toprule
Method & FID$\downarrow$ & KID$\downarrow$ & COV-CD$\uparrow$ & MMD-CD$\downarrow$ \\
\midrule
GaussianGPT & 188.3 & \textbf{91.9} & 40.6 & 1926 \\
\rowcolor{oursblue}
\textbf{GaussianDiT-B} & \textbf{187.9} & 99.4 & \textbf{64.1} & \textbf{1104} \\
\bottomrule
\end{tabular}%
}
\end{table}

\begin{table}[t]
\centering
\caption{\textbf{Scene completion.} Image metrics use full paired views and source-Gaussian references. KID and CD are scaled by $10^3$.}
\label{tab:conditional_generation}
\footnotesize
\setlength{\tabcolsep}{4.0pt}
\resizebox{0.98\linewidth}{!}{%
\begin{tabular}{lcccccc}
\toprule
Method & FID$\downarrow$ & KID$\downarrow$ & PSNR$\uparrow$ & SSIM$\uparrow$ & LPIPS$\downarrow$ & CD$\downarrow$ \\
\midrule
GaussianGPT & 182.2 & 94.0 & 11.97 & 0.396 & 0.654 & 5737 \\
\rowcolor{oursblue}
\textbf{GaussianDiT-B} & \textbf{154.0} & \textbf{64.7} & \textbf{14.87} & \textbf{0.540} & \textbf{0.579} & \textbf{163} \\
\bottomrule
\end{tabular}%
}
\end{table}

\begin{figure*}[t]
    \centering
    \includegraphics[width=0.95\linewidth]{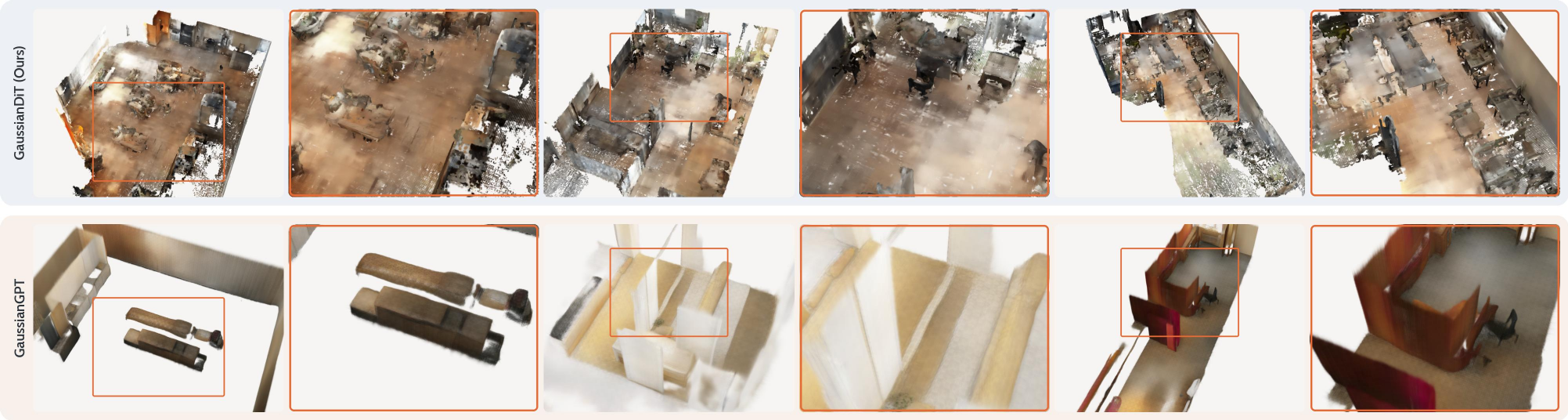}
    \caption{\textbf{Unconditional Gaussian scene generation.}
    Samples from GaussianDiT (top) and GaussianGPT (bottom),
    generated within prescribed scene extents without observed content.}
    \label{fig:unconditional_generation}
    \vspace{-1em}
\end{figure*}

\paragraph{Unconditional generation.}
Table~\ref{tab:unconditional_generation} shows that GaussianDiT improves geometric coverage and minimum matching distance over GaussianGPT.
Coverage increases from 40.6\% to 64.1\%, while the lower MMD-CD indicates closer geometric matches to the reference scenes.
Together, these results show that the generated set represents a broader range of reference structures with greater geometric fidelity.
The appearance metrics are mixed, with comparable FID and lower KID for GaussianGPT.
Figure~\ref{fig:unconditional_generation} illustrates the generated scene organization.
The GaussianDiT samples contain more populated interiors, with better details.

\begin{figure*}[t]
    \centering
    \includegraphics[width=0.95\linewidth]{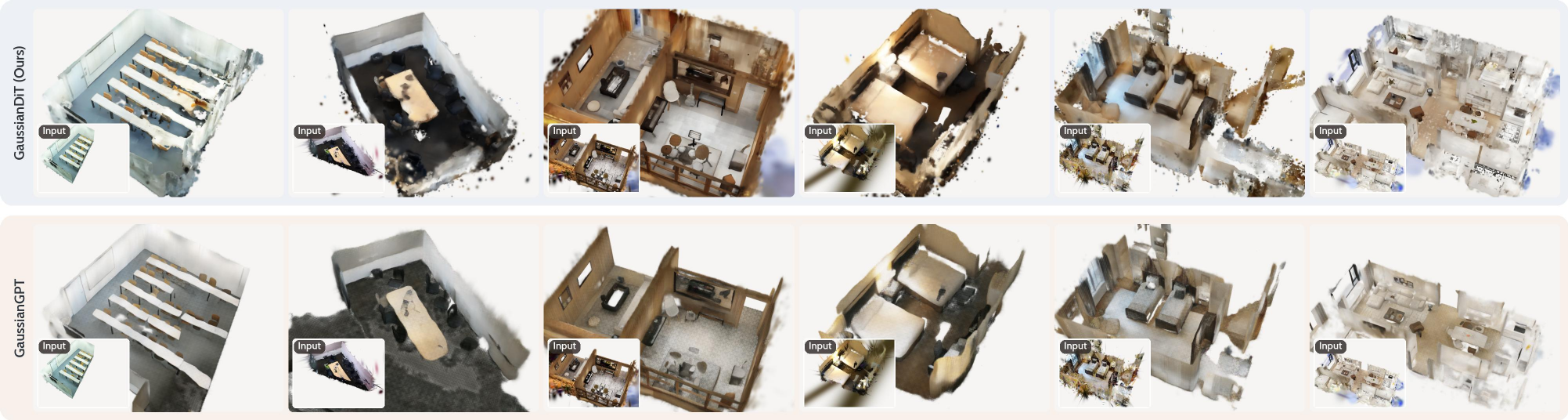}
    \caption{\textbf{Scene completion from partial observations.}
    GaussianDiT (top) and GaussianGPT (bottom) complete identical
    partial inputs, shown in the insets.
    Outputs are rendered from matching viewpoints. (Zoom in for better comparison)}
    \label{fig:scene_completion}
\end{figure*}

\paragraph{Scene completion.}
Given identical partial observations, GaussianDiT improves every reported completion metric in Tab.~\ref{tab:conditional_generation}.
The gains span paired image fidelity, rendered-view distributions, and Gaussian-center geometry, showing that the completed scenes agree more closely with their source references.
Figure~\ref{fig:scene_completion} illustrates how the generated content extends the observed scene structure.
The classroom examples continue repeated furniture arrangements, while the residential examples extend walls, floors, and furnishings around the known regions.
\vspace{-1em}

\begin{figure}[t]
    \centering
    \includegraphics[width=0.95\linewidth]{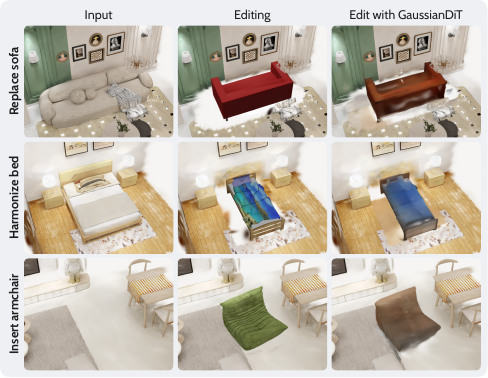}
    \caption{\textbf{Local Gaussian scene editing.}
Rows show different editing commands.
Columns show original scenes, modified Gaussian inputs, and results refined by GaussianDiT.}
    \label{fig:scene_editing}
    \vspace{-1em}
\end{figure}

\paragraph{Local scene editing.}
The same spatial conditioning mechanism supports local scene editing, as shown in Fig.~\ref{fig:scene_editing}.
We demonstrate sofa replacement, bed appearance harmonization, and armchair insertion.
Starting from modified Gaussian inputs, GaussianDiT uses the surrounding scene as spatial context to refine the edited regions.
The results adapt the appearance of introduced furniture and harmonize the edited bed while retaining the surrounding furniture layout.
Additional editing examples and implementation details are provided in the supplementary material.

\paragraph{Efficiency.}
Table~\ref{tab:efficiency} times generation and decoding on eight shared test crops using one H200.
GaussianDiT produces a decoded scene in approximately two seconds with a generator of comparable size and a slightly larger decoder.

\begin{table}[t]
\centering
\caption{\textbf{Parameters and generation time.} Generator/decoder parameters and seconds per scene on one H200.}
\label{tab:efficiency}
\footnotesize
\setlength{\tabcolsep}{4.7pt}
\resizebox{0.98\linewidth}{!}{%
\begin{tabular}{lccccc}
\toprule
Method & Gen. & Dec. & Uncond. & Cond. & Speedup \\
\midrule
GaussianGPT & 327M & 85M & 952 & 340 & $1\times$ \\
\rowcolor{oursblue}
\textbf{GaussianDiT-B} & 314M & 118M & \textbf{2.1} & \textbf{2.1} & \textbf{458$\times$/161$\times$} \\
\bottomrule
\end{tabular}%
}
\end{table}

\subsection{Ablation Studies}
\label{sec:ablation_results}
\providecommand{\dflt}{$^\dagger$}
\begin{table}[t]
\centering
\caption{\textbf{GaussianVAE design studies.}
(a) Cumulative recipe about the loss terms. 
(b) Channels sizes.
(c) Cell sizes
Noisy PSNR adds $\mathcal{N}(0,I)$ latent noise.
$^\dagger$ marks the short-budget preference. Our final training used an extended training of (a4) + b(2) + c(2). }
\label{tab:abl_tokenizer}
\footnotesize
\setlength{\tabcolsep}{4.3pt}
\resizebox{0.98\linewidth}{!}{%
\begin{tabular}{lccccc}
\toprule
Variant & PSNR$\uparrow$ & SSIM$\uparrow$ & LPIPS$\downarrow$ & CD$\downarrow$ & Noisy$\uparrow$ \\
\midrule
(a1) $\mathcal{L}_\text{G}$ & 13.11 & 0.499 & 0.701 & 2.74 & 11.39\\
(a2) $\mathcal{L}_\text{G}+\mathcal{L}_K$ & 15.18 & 0.510 & 0.637 & 1.62 & 14.95 \\
(a3) $\mathcal{L}_\text{G}+\mathcal{L}_K+\mathcal{L}_\text{R}$ & 15.35 & 0.515 & 0.630 & 1.78 & 15.06 \\
(a4) $\mathcal{L}_\text{G}+\mathcal{L}_K+\mathcal{L}_\text{R}+\mathcal{L}_\text{occ}$\dflt & 16.22 & 0.545 & 0.610 & 1.39 & 15.94 \\
(a5) More Rendering Views & 16.58 & 0.555 & 0.597 & 1.21 & 16.25 \\
\midrule
(b1) $C=128$ & 16.11 & 0.542 & 0.614 & 1.47 & 15.61 \\
(b2) $C=256$\dflt & 16.22 & 0.545 & 0.610 & 1.39 & 15.94 \\
(b3) $C=512$ & 16.20 & 0.545 & 0.604 & 1.50 & 16.05 \\
\midrule
(c1) 16\,cm & 17.78 & 0.593 & 0.531 & 0.41 & 14.21 \\
(c2) 32\,cm\dflt & 16.22 & 0.545 & 0.610 & 1.39 & 15.94 \\
(c3) 64\,cm & 13.48 & 0.459 & 0.702 & 154.38 & 13.44 \\
\midrule
(d) w/o Chorus & 17.01 & 0.586 & 0.483 & 1.14 & 16.08 \\
\textbf{GaussianVAE} & 19.55 & 0.635 & 0.452 & 0.39 & 18.33 \\
\bottomrule
\end{tabular}%
}
\vspace{-1em}
\end{table}

\paragraph{Ablations about GaussianVAE.}
All variants in Tab.~\ref{tab:abl_tokenizer}(a)--(c) are trained for 50K updates to guide configuration selection before full training.
The cumulative loss study in (a) shows that count and occupancy supervision improve both appearance and geometry, while rendering supervision improves visual fidelity.
Additional rendering views yield further gains.
The channel study in (b) favors $C=256$, which provides comparable clean reconstruction to 512 channels with a smaller representation.
The spatial study in (c) reveals a trade-off: 16\,cm cells improve clean reconstruction, whereas 32\,cm cells better preserve reconstruction quality under latent noise.
Based on these short-budget studies, we select (a4), (b2), and (c2), corresponding to the full reconstruction objective, 256 latent channels, and 32\,cm cells.
We extend this configuration to 350K updates in total to obtain the final GaussianVAE.
The comparison without pretrained weights also uses 350K updates and performs worse across all reported metrics, supporting the benefit of pretrained scene features at the full training budget.
\vspace{-1em}




\begin{table}[t]
\centering
\caption{\textbf{GaussianDiT model capacity.}
KID is scaled by $10^3$.}
\vspace{-0.5em}
\label{tab:abl_generator}
\footnotesize
\setlength{\tabcolsep}{2.5pt}
\resizebox{0.98\linewidth}{!}{%
\begin{tabular}{@{}lrrrccccc@{}}
\toprule
\multicolumn{4}{c}{}
& \multicolumn{2}{c}{Unconditional}
& \multicolumn{3}{c}{Completion} \\
\cmidrule(lr){5-6}\cmidrule(lr){7-9}
Variant & Width & Depth & Params
& FID$\downarrow$ & KID$\downarrow$
& FID$\downarrow$ & KID$\downarrow$ & PSNR$\uparrow$ \\
\midrule
GaussianDiT-S & 768 & 12 & 136M
& 206.8 & 121.6 & 159.5 & 71.2 & 14.50 \\
GaussianDiT-L & 1280 & 20 & 606M
& 182.6 & 100.9 & 154.8 & 66.1 & 14.79 \\
\midrule
\textbf{GaussianDiT-B} & 1024 & 16 & 314M
& 187.9 & 99.4 & 154.0 & 64.7 & 14.87 \\
\bottomrule
\end{tabular}%
}
\vspace{-1em}
\end{table}

\paragraph{Capacity and token design.}
Table~\ref{tab:abl_generator} reports budgets per comparison.  GaussianDiT-L achieves lower unconditional FID, while GaussianDiT-B obtains better unconditional KID and completion scores with fewer parameters.
We therefore use GaussianDiT-B for the main experiments.
Additional ablations on training duration, timestep shift, and token compression are provided in the supplementary material.

\begin{table}[t]
\centering
\caption{\textbf{Flow objective and context ablations.}
All variants use the same training budget.
The reference uses clean-token prediction with Eq.~\ref{eq:latent_diffusion_loss} and $\lambda_\beta=16$.
In (b1), only feature supervision outside $\mathcal{S}$ is removed.
Completion receives observations in every setting.}
\label{tab:abl_flow_loss}
\footnotesize
\setlength{\tabcolsep}{3.0pt}
\resizebox{0.98\linewidth}{!}{%
\begin{tabular}{lccccc}
\toprule
 & \multicolumn{2}{c}{Unconditional}
 & \multicolumn{3}{c}{Completion} \\
\cmidrule(lr){2-3}\cmidrule(lr){4-6}
Variant
& FID$\downarrow$ & KID$\downarrow$
& FID$\downarrow$ & KID$\downarrow$ & PSNR$\uparrow$ \\
\midrule
(a1) $v$-prediction
& 215.6 & 128.3 & 162.0 & 72.9 & 14.40 \\
(a2) w/o inverse-time weighting
& 195.8 & 116.7 & 158.0 & 67.7 & 14.81 \\
(b1) w/o unsupported-cell loss
& 187.2 & 99.1 & 155.3 & 65.8 & 14.78 \\
(b2) $\lambda_\beta=1$
& 191.9 & 104.9 & 157.4 & 66.5 & 14.65 \\
(c) w/o context training
& 197.4 & 115.5 & 185.2 & 90.8 & 11.67 \\
\midrule
\textbf{GaussianDiT-B}
& 189.9 & 107.4 & 156.3 & 67.6 & 14.69 \\
\bottomrule
\end{tabular}%
}
\vspace{-1.5em}
\end{table}

\paragraph{Prediction, support, and context.}
Table~\ref{tab:abl_flow_loss} examines the prediction parameterization, the terms in Eq.~\ref{eq:latent_diffusion_loss}, and spatial-context training.
Clean-token prediction with velocity supervision improves both generation and completion over direct velocity prediction.
Removing inverse-time weighting improves paired PSNR but worsens image-distribution scores.
Restricting feature supervision to cells in $\mathcal{S}$, with support-indicator supervision unchanged, improves the reported metrics.
Reducing $\lambda_\beta$ from 16 to 1 improves KID but worsens FID and completion PSNR.
The largest degradation in completion occurs when spatial-context training is removed, despite providing observations during sampling.
This result supports explicitly learning to use partial spatial context during training.
\section{Conclusion}
\label{sec:conclusion}

We presented GaussianDiT, an efficient framework for native indoor 3D Gaussian scene generation via diffusion. We proposed a novel GaussianVAE which combines multiscale features from a pretrained 3DGS foundation model with raw Gaussian attributes using an Attention Adapter, yielding compact continuous spatial latents.
Our Hierarchical Adaptive Gaussian Decoder adaptively allocates Gaussian primitives to recover fine geometry and appearance details, from fewer latents.
Finally, a single Rectified Flow Transformer jointly generates latent features and spatial support, enabling unconditional generation, scene completion, and local editing.
Our experiments show improved reconstruction, broader geometric coverage, and more accurate completion.
GaussianDiT produces decoded scenes in approximately two seconds, achieving a $458\times$ speedup over our baseline.
\vspace{-4mm}
\paragraph{Limitations.}
We trained and evaluated GaussianDiT in indoor scenes, and its suitability for other environments remains untested.
Generation currently operates within a fixed spatial volume and extension requires additional method changes.
The model was also trained on reconstructed Gaussian scenes,
so missing or error-prone geometry in the training
data may affect the fidelity of generated scenes.

\clearpage
\newpage
\section*{LLM Usage Statement}
In this work, we used generative AI (ChatGPT and Claude and Gemini) tools to aid and polish the writing of the manuscript.
We have reviewed and revised all AI-assisted text and verified the technical content and citations.
We take responsibility for the final content of this work, including text and claims produced with the aid of generative AI. We also used generative AI (Claude) to assist coding and development. 

{
    \small
    \bibliographystyle{ieeenat_fullname}
    \bibliography{main}
}


\end{document}